\documentclass[letterpaper, 10 pt, conference]{ieeeconf}  

\IEEEoverridecommandlockouts                              

\usepackage{graphicx} 
\usepackage{xcolor}
\usepackage{algorithm}
\usepackage{algpseudocode}
\usepackage{tabularx}
\usepackage{booktabs}
\usepackage{multirow}
\usepackage{makecell}
\usepackage{flushend}
\usepackage{balance}
\usepackage{stfloats}
\usepackage{float}
\usepackage{placeins}
\usepackage{url}
\usepackage{hyperref}
\usepackage{xurl}
\usepackage{eso-pic}
\renewcommand{\textcolor}[2]{#2}
\algrenewcommand\algorithmicrequire{\textbf{Input:}}
\algrenewcommand\algorithmicensure{\textbf{Output:}}

\newcommand{\IEEEcopyrightnotice}{%
    \AddToShipoutPictureFG*{%
        \AtPageLowerLeft{%
            \raisebox{0.35in}[0pt][0pt]{%
                \makebox[\paperwidth][c]{%
                    \fbox{%
                        \parbox{%
                            \dimexpr\textwidth-2\fboxsep-2\fboxrule
                        }{%
                            \footnotesize
                            \copyright\ 2026 IEEE. Personal use of
                            this material is permitted. Permission
                            from IEEE must be obtained for all other
                            uses, in any current or future media,
                            including reprinting/republishing this
                            material for advertising or promotional
                            purposes, creating new collective works,
                            for resale or redistribution to servers
                            or lists, or reuse of any copyrighted
                            component of this work in other works.
                        }%
                    }%
                }%
            }%
        }%
    }%
}
\title{\LARGE \bf
From Demonstrations to Symbolic Planning:
Robotic Scene Graph Generation via Symbolic-Consistent Temporal Abstraction
}

\author{Haoyi Zheng$^{1}$, Daniel Sliwowski$^{1}$, Dongheui Lee$^{1,2}$ 
\thanks{$^{1}$Haoyi Zheng, Daniel Sliwowski and Dongheui Lee are with Autonomous Systems Lab, TU Wien, Austria. {\tt\small \{haoyi.zheng, daniel.sliwowski, dongheui.lee\}@tuwien.ac.at}}
\thanks{$^{2}$Dongheui Lee is also with the Institute of Robotics and Mechatronics, German Aerospace Center (DLR), Germany.}
\thanks{\textcolor{blue}{This work is supported in part by Korea Ministry of Trade, Industry and Energy (MOTIE)  (RS-2024-00416440), EU project INVERSE (101136067), and NRF Future Pioneering Convergence Science and Technology Development Program (RS-2026-25547694).}}
\thanks{\textcolor{blue}{Details are available on the project website:
\url{https://tuwien-asl.github.io/sg2sp-humanoids-2026/}}}
}

\begin{document}

\maketitle

\thispagestyle{empty}
\pagestyle{empty}
\IEEEcopyrightnotice

\begin{abstract}
Robotic demonstrations provide a rich source of task knowledge\textcolor{blue}{, which could be leveraged for robotic task planning. Explicit symbolic representations offer a structured interface between robotic observations and symbolic planning, enabling task knowledge to be reused across different tasks. However, constructing planning-ready symbolic representations from robotic demonstrations remains challenging, particularly in achieving temporally consistent abstraction and accurately grounded symbolic states.}
We propose a framework that converts robotic demonstrations into planning-ready symbolic representations by first segmenting demonstrations into symbolically consistent segments and then generating a symbolic scene graph for each segment through robot-prior-informed reasoning. The resulting scene graphs are further lifted into reusable Planning Domain Definition Language (PDDL) operators for downstream symbolic planning. \textcolor{blue}{Experiments on a multi-task manipulation dataset show that our method produces more accurate and planning-ready scene graphs than existing zero-shot baselines while avoiding excessive VLM inference.} We further demonstrate a pipeline that reuses the automatically lifted symbolic operators for planning on previously unseen real-world tasks. 
\end{abstract}

\section{Introduction}
Robotic demonstrations contain reusable task knowledge, yet automatically transforming demonstrations into reusable symbolic planning knowledge remains an open challenge. In well-defined setups and with well-designed prompts, modern Vision-Language Models (VLMs) can directly generate action sequences, behavior trees, or Planning Domain Definition Language (PDDL) files from robotic observations \cite{wang2025vlm,ao2025llm,aregbede2025here}. \textcolor{blue}{These works demonstrate the potential of VLMs for semantic understanding and flexible reasoning in certain domains. Building on these capabilities, we explore how to extract structured symbolic representations from robotic demonstrations to capture underlying task knowledge. This knowledge can then be transformed into reusable, transferable symbolic planning knowledge compatible with established planners.}
Among various symbolic representations, scene graphs provide a natural bridge between perception and symbolic planning by maintaining explicit correspondences between symbolic entities and raw observations. 

\begin{figure}[!t]
    \centering
    \includegraphics[width=0.95\linewidth]{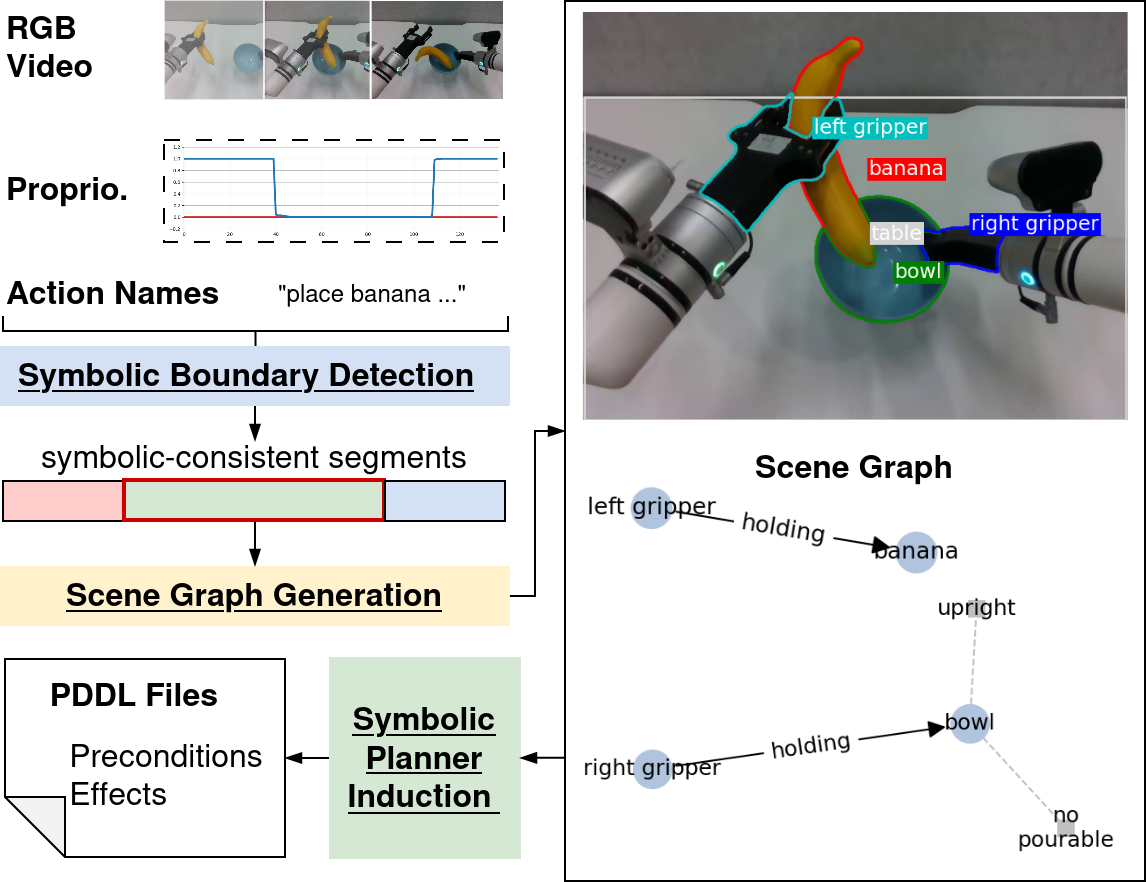}
    \caption{Our framework bridges robotic demonstrations and symbolic planning by transforming demonstrations into planning-ready symbolic scene graphs and reusable planning operators. It first identifies temporally consistent symbolic segments, constructs symbolic scene graphs, and finally induces planning operators for downstream task planning.}
    \label{fig:teaser}
\end{figure}

Recent VLMs have enabled zero-shot scene graph generation \cite{dutta2025open, elskhawy2025prism}. However, existing methods perform frame-wise inference and do not exploit temporal structure in robotic demonstrations. \textcolor{blue}{Robotic manipulation, in contrast, requires} not only understanding the spatial configuration of a scene (e.g., objects and their relations), but also capturing the temporal evolution of demonstrations (e.g., action sequences and symbolic state changes). Although observations are captured continuously, the underlying symbolic world state changes only when a manipulation action alters object states or relations. Repeatedly invoking a VLM for every frame is therefore not only computationally expensive but also prone to producing temporally inconsistent symbolic representations due to independent predictions across adjacent frames. Therefore, segmenting a demonstration and generating scene graphs for each segment provides a natural way to abstract robotic demonstrations into symbolic representations.

Moreover, symbolic representations for robotic task planning should be logically coherent, unambiguous, and manipulation-centered. Existing scene graph generation methods primarily target scene understanding rather than task planning \cite{li2024scene}. Compared with general visual data, robotic demonstration datasets naturally incorporate synchronized robot observations. Moreover, robotic application scenarios generally exhibit a constrained distribution of manipulation-relevant objects and interactions, providing valuable cues for constructing planning-ready symbolic representations.


We argue that robotic demonstrations provide substantially richer prior knowledge than generic images. Instead of asking a VLM to freely generate scene graphs, we exploit robot-specific priors—including temporal consistency, manipulation-oriented object typing, and gripper observations to guide symbolic abstraction. In this work, we propose a framework that first segments robotic demonstrations into symbolic-consistent segments and generates scene graphs with a VLM in a zero-shot manner. Moreover, we demonstrate that the generated scene graphs can be used to induce reusable PDDL planning operators for downstream task planning. Our contributions are:
\begin{itemize}
    \item \textbf{A symbolic boundary detection method} for accurate zero-shot temporal abstraction of robotic demonstrations into symbolically consistent segments.

    \item \textbf{A scene graph generation framework} that leverages manipulation object typing, robot observations, and physical support reasoning to generate planning-ready symbolic scene graphs.

    \item \textbf{A symbolic lifting pipeline} that automatically induces reusable PDDL operators from grounded scene graphs, bridging foundation-model perception and symbolic task planning.
\end{itemize}

\section{Related Works}
\subsection{VLM-Driven Scene Graph Generation}
With the development of VLMs, the paradigm of scene graph generation has shifted from a detection-classification-centered problem to a structured generation task \cite{li2024pixels} and has been proven to be beneficial for downstream reasoning such as Visual Question Answering (VQA) \cite{mitra2024compositional}. More recently, zero-shot scene graph generation frameworks with modern VLMs have been developed \cite{dutta2025open,elskhawy2025prism,gu2024conceptgraphs}. These methods exploit visual priors, including spatial constraints \cite{dutta2025open,elskhawy2025prism,gu2024conceptgraphs} and semantic priors \cite{dutta2025open}, to reduce the search space of candidate object relations. Nevertheless, such priors are primarily designed for generic image understanding and remain largely vision-centric. In robotic manipulation, richer sources of structured information are naturally available, including robot proprioceptive states (e.g., gripper status) and object-gripper geometric relationships. Moreover, scene graphs in robotic manipulation should be planner-ready representations rather than purely language descriptions, placing higher demands on semantic correctness and physical consistency.

\subsection{Temporal Segmentation of Robotic Demonstrations}
\textcolor{blue}{For long-horizon robotic demonstrations, temporal segmentation aims to partition demonstrations into meaningful task phases. Existing methods exploit visual cues, such as handcrafted image features \cite{lu2025koi,ye2026unidomain} and pretrained visual embeddings used by Universal Visual Decomposer (UVD) \cite{zhang2024universal} and Action Boundary Detection (ABD) \cite{yang2025extracting,du2022fast}, or semantic cues obtained from tracking entities like hands \cite{wang2025vlm} and manipulated objects \cite{li2025okami}. However, visual changes may not reflect semantic state transitions \cite{chen2025towards}. Robotic demonstrations also provide symbolic cues, including object proximity \cite{caccavale2019kinesthetic} and gripper states \cite{chen2025towards,eiband2023online}. Unlike prior work relying on fiducial markers in constrained environments \cite{caccavale2019kinesthetic}, our method combines these cues with foundation models to identify symbolically consistent segments across diverse manipulation tasks.}

\subsection{Symbolic Task Planning with VLM and LLMs}
\textcolor{blue}{Recent advances in VLMs and large language models (LLMs) have enabled robotic task planning with reduced reliance on manually specified symbolic planning pipelines.} Existing works have explored generating PDDL problems \cite{aregbede2025here, shirai2024vision}, step-wise descriptions\cite{wang2025vlm}, and behavior trees\cite{ao2025llm,zhao2026video} using foundation models, allowing robots to perform high-level reasoning from observations. More recently, \cite{ekpo2026verigraph} has demonstrated that scene graphs could be used to facilitate VLM-driven planning. While these approaches show impressive planning capabilities, they primarily focus on the planning process itself rather than constructing a reusable symbolic world representation that bridges perception and reasoning. In particular, an effective intermediate representation should both facilitate turning continuous observations into structured symbolic states (lifting) and preserve explicit mapping between symbolic entities and their corresponding visual observations (grounding). Scene graphs naturally satisfy these requirements, motivating our focus on reliable scene graph construction as the interface between perception and symbolic planning.

\section{Problem Statement}
We consider the problem of constructing a sequence of temporally consistent symbolic scene graphs from robotic demonstrations. The input consists of three modalities: (i) an RGB video sequence $\mathcal{V}=\{\mathcal{I}_t\}_{t=1}^T$, (ii) synchronized robot observations containing gripper states $\mathcal{R}=\{r_t\}_{t=1}^T$ and (iii) action annotations $\mathcal{T}=\{\tau_i\}_{i=1}^N$, where $N$ is the number of actions, and each $\tau_i$ is a triplet of action $a$, start time $t_a^{start}$ and end time $t_a^{end}$. These temporal intervals are not required to be accurate, and the actions are not necessarily atomic ones. Moreover, we assume we know the set of objects in the scene $\mathcal{O}=\{o_i\}_{i=1}^M$, where $M$ is the number of objects. 

Our objective is to infer a sequence of symbolic scene graphs, $\mathcal{G}=\{G_i\}_{i=1}^K$, and their corresponding symbolic-consistent segment $\mathcal{P}=\{p_i\}_{i=1}^K$, where $K$ is the number of symbolic-consistent segments. Each $G_i$ is a scene graph, $G_i=(O_i,E_i,A_i)$. $O_i\subseteq\mathcal{O}$ are the objects. The object-object relations $E_i$ and object attributes $A_i$ are represented using binary predicates. Different from scene graph generation where only relations $E_i$ are considered, we keep $A_i$ because they are necessary for task planning. Given the relation predicate set $\mathcal{E}_{pred}$ and attribute predicate set $\mathcal{A}_{pred}$, $E_i\subseteq O\times \mathcal{E}_{pred}\times O$ is the relations set and $A_i\subseteq O\times \mathcal{A}_{pred}$ is the attributes set. Every graph $G_i$ is mapped to its temporal symbolic-consistent segments $p_i=(t_{si}^{start},t_{si}^{end})$, where $G_i$ maintains valid throughout the interval. The resulting sequence of scene graphs serves as a grounded symbolic representation that can be further lifted into symbolic planning formalisms such as PDDL, which can be used for a generalizable task planner.

\section{Methodology}
\begin{figure*}[htb]
    \centering
    \vspace{6pt}
    \includegraphics[width=0.9\linewidth]{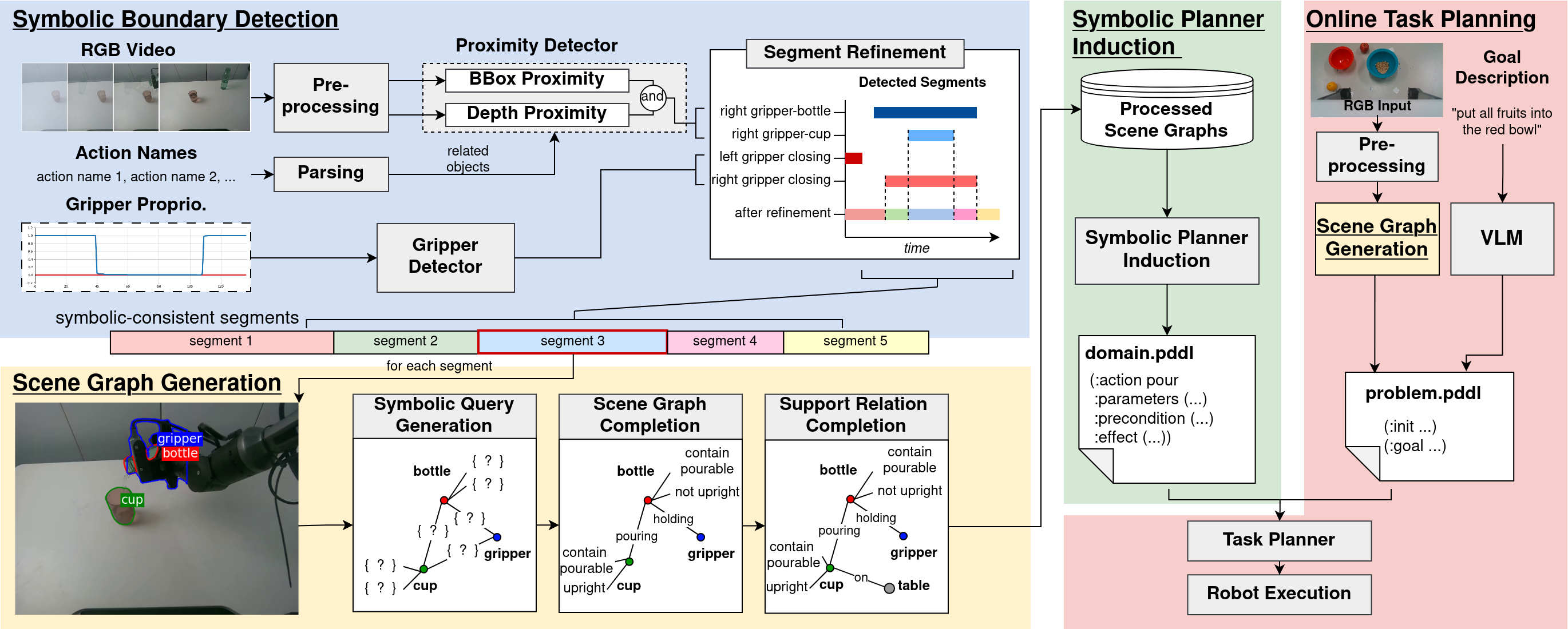}
    \caption{Overview of the framework. First, symbolic boundary detection outputs symbolic-consistent segments of the demonstration (Section \ref{SBD Paragraph}). Second, with each symbolic-consistent segment, we generate scene graphs in three stages: symbolic query generation, scene graph completion, and support relation completion (Section \ref{SGG Paragraph}). Moreover, with the scene graphs, we induce PDDL files for a downstream symbolic task planner (Section \ref{SPI Paragraph}). Finally, we reuse the induced planning domain knowledge and scene graph generation framework to achieve online task planning on unseen new tasks (Section \ref{OTP Paragraph}).}
    \label{fig:overall}
\end{figure*}
\subsection{Symbolic Boundary Detection}\label{SBD Paragraph}
In this study, we define a symbolic-consistent segment as a temporal interval within which task-relevant symbolic relations remain invariant. Given robotic RGB video $\mathcal{V}$, robot proprioceptive data $\mathcal{R}$, and action-level language descriptions $\mathcal{T}$, our goal at this stage is to find symbolically consistent segments $\mathcal{P}$. For example, the task \textit{"pour water into cup with left gripper"}, could involve three segments like \textit{"holding bottle before pouring"}, \textit{"pouring water into cup"}, and \textit{"holding bottle after pouring"}. To achieve this sub-task level segmentation, we develop the pipeline as shown in Figure \ref{fig:overall}.

\noindent{\textbf{Preprocessing:}} 
\textcolor{blue}{Assuming that a list of objects in the scene is given,} we detect all \textcolor{blue}{non-gripper} objects using Grounding-DINO \cite{liu2024grounding} and track them throughout the video with Segment Anything 3 (SAM3) \cite{carion2025sam}. The grippers are detected separately using a fine-tuned YOLOv8 model and also tracked with SAM3. To avoid SAM3 segmenting the entire robot arm, gripper masks are refined by intersecting the SAM3 masks with the corresponding YOLOv8 bounding boxes. Finally, depth maps are estimated using Video Depth Anything \cite{chen2025video}.

\noindent{\textbf{Symbolic Segmentation:}} 
There are two types of detectors in our symbolic segmentation framework: proximity detectors and gripper detectors. The proximity detector offers us information about which object the gripper is potentially interacting with, and the gripper detector gives us the exact boundary of grasping or releasing. The proximity detector involves 3 modules: language parsing, bounding-box proximity (BBox proximity), and depth proximity.
\begin{itemize}
    \item \textit{Language Parsing:} We extract action-related nouns from the language description and match them to the detected objects and grippers using Sentence-BERT \cite{reimers2019sentence} embedding similarity.
    \item \textit{Bounding-box Proximity:} We take the bounding boxes from the selected objects' or grippers' SAM3 masks and calculate pairwise proximity according to the overlap between the gripper's and the object's inflated bounding boxes. 
    \item \textit{Depth Proximity:} We also compute depth proximity. For each object pair, we calculate their average depth difference and determine depth proximity by thresholding the depth difference.
\end{itemize}
The final proximity is determined by the intersection of the bounding-box proximity and the depth proximity. Moreover, the gripper detectors are implemented by thresholding the gripper open scales. \textcolor{blue}{The parameters are manually selected, with the bounding-box inflation ratio and depth-difference threshold shared across tasks, while the gripper-width threshold is task-specific due to different gripper types and objects' sizes.} Finally, we combine all the segments detected by both proximity and gripper detectors.

\noindent{\textbf{Segment Refinement:}}
Although changes in proximity and gripper states provide useful cues for symbolic state transitions, directly treating every change as a segment boundary often leads to over-segmentation. To address this, we refine the segments by removing unnecessary segments. Specifically, we discard gripper-closing events that are not supported by object-proximity cues, and remove redundant proximity segments when corresponding gripper boundaries are detected, as gripper state transitions are regarded as reliable and less uncertain cues \cite{eiband2023online}. In addition, bimanual manipulation may produce duplicated proximity observations for the same interaction. We therefore merge such segments by removing proximity segments whose temporal IoU exceeds a threshold.
\subsection{Scene Graph Generation}\label{SGG Paragraph}
\begin{figure*}[htb]
    \centering
    \vspace{6pt}
    \includegraphics[width=\linewidth]{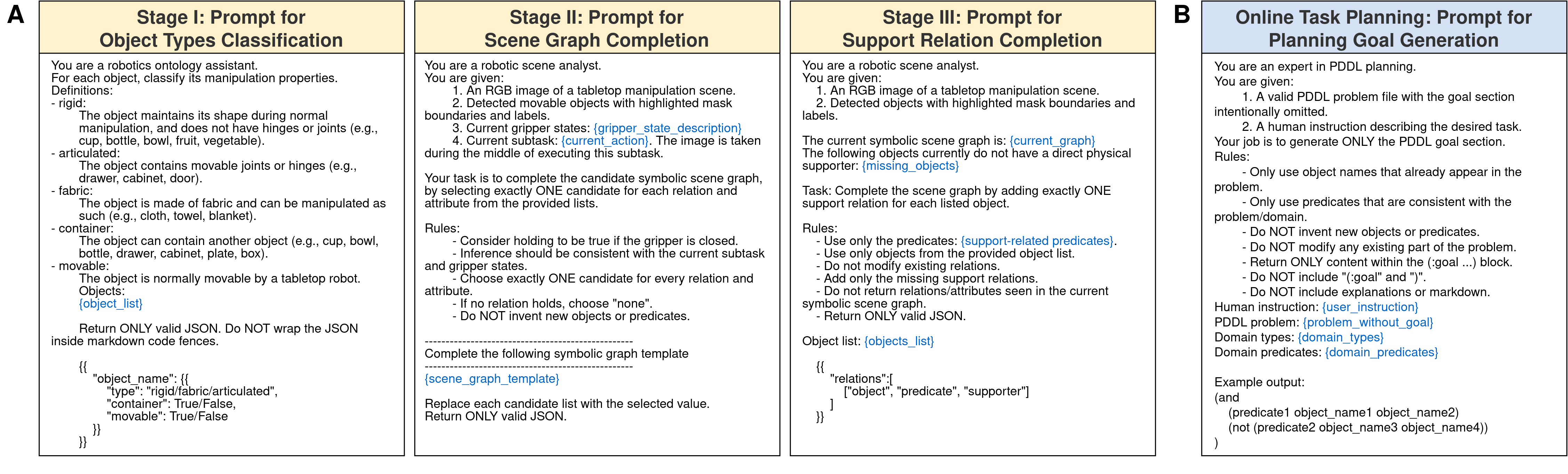}
    \caption{VLM prompting details. (A) Prompts for VLM in different stages of scene graph generation (Section \ref{SGG Paragraph}). (B) Prompts for VLM in online task planning goal generation (Section \ref{OTP Paragraph}).  Parameters in braces are highlighted in blue.}
    \label{fig:prompt}
\end{figure*}

We formulate the scene graph generation problem as a template completion problem, rather than a pairwise relation generation problem as seen in \cite{dutta2025open, elskhawy2025prism, gu2024conceptgraphs}. As shown in Figure \ref{fig:overall}, our method involves three stages: symbolic query generation, scene graph completion, and support relation completion. Notably, we assume that we are generating scene graphs in a closed vocabulary manner, where the set of possible predicates and the types of objects involved for the predicates are known. The prompts are shown in Figure \ref{fig:prompt} (A).

\noindent{\textbf{Stage I: Symbolic Query Generation:}} In this stage, we first construct a symbolic query template specifying candidate object relations and object attributes. This formulation avoids free VLM generation and instead organizes the reasoning process into a set of structured queries. We first acquire manipulation-oriented object types for all appeared objects. For example, a cup's type is \textit{container}. \textcolor{blue}{In practice, we cache the mapping from objects to their types, invoking the VLM only for unknown objects once and reusing the cached mappings thereafter.} We then identify candidate object-object and gripper-object pairs using bounding-box and depth proximity. Symbolic queries are instantiated according to predicate applicability with our predicate vocabulary. For example, a bottle-cup pair could be assigned with \{\textit{pouring}, \textit{none}\}, and a bottle could be assigned with attribute \{\textit{contain\_pourable}, \textit{no\_pourable\}}. 

\noindent{\textbf{Stage II: Scene Graph Completion:}} With the generated queries, we then prompt the VLM to complete them. Given an image observation, scene graph template, action context, and the binary gripper states, the VLM completes the symbolic queries to output scene graphs, instead of generating arbitrary object relations from scratch. Moreover, we adopted the idea of visual prompting from \cite{wang2025vlm}, where we highlight the objects in the image with colored mask contours and text labels as shown in Figure \ref{fig:overall}. 

\noindent{\textbf{Stage III: Support Relation Completion:}} Although the symbolic query completion stage predicts local object relations, the resulting scene graph may still violate physical support constraints. We therefore introduce a lightweight support reasoning stage to recover missing support relations. We define a scene graph as physically consistent if every object is ultimately supported by either a gripper or a supporting surface through support relations such as \textit{holding}, \textit{inside}, or \textit{on}, depending on the predicate vocabulary. First, we construct a directed support graph by selecting all support-related predicates into a unified support graph. Then, for every object $o\in O$ \textcolor{blue}{(except for grippers and the supporting surface like the table)}, we examine whether it has a direct support parent in the support graph. Objects with in-degree $\deg^{-}(o)=0$ are regarded as physically incomplete. \textcolor{blue}{If physically incomplete objects exist, we invoke the VLM once to recover their missing support relations and merge these support relations into the original scene graph to produce the final physically consistent representation.}

\subsection{Symbolic Planner Induction}\label{SPI Paragraph}
The symbolic scene graphs generated in the previous stage are not the final objective of our framework. Instead, they serve as grounded symbolic world representations that should be automatically lifted into symbolic planning formalisms. In this work, we demonstrate this capability by inducing a PDDL planning domain from the generated scene graphs. Specifically, we aim to obtain the operators:
\begin{equation}
    \alpha=\langle\mathrm{param},\mathrm{pre},\mathrm{eff^+},\mathrm{eff}^-\rangle
\end{equation}
where $\mathrm{param}$ are parameters of the operator, which is a sequence of involved objects, with order and object types. $\mathrm{pre},\mathrm{eff^+}$ and $\mathrm{eff}^-$ stand for preconditions, add effects, and delete effects, respectively. 

For each action $a$ in the processed dataset, we select the initial frame scene graph $G_0$ and end frame scene graph $G_1$. A transition associated with action $a$ is represented as $T(a)=(G_0,G_1,\mathrm{eff_a^+},\mathrm{eff}_a^-)$. We compute $\mathrm{eff_a^+},\mathrm{eff}_a^-$ as the difference between the initial and final scene graphs.
\begin{equation}
    \mathrm{eff}_a^+ = G_1\setminus G_0,\ 
    \mathrm{eff}_a^- = G_0\setminus G_1
\end{equation}
Transition effects $\mathrm{eff}_a^+$ and $\mathrm{eff}_a^-$ are grounded with specific object instances, whereas operator effects $\mathrm{eff}^+$ and $\mathrm{eff}^-$ are their lifted, object-agnostic counterparts. We therefore replace the object with its object type obtained in Section IV.B. Both action descriptions and scene graph entities are converted into symbolic object types. For example: action description \textit{"Grasp the green bottle with the right gripper"} can be converted to \texttt{grasp}(\textit{container}, \textit{gripper}), and scene graph edge on(\textit{blue bowl}, \textit{table}) can be converted to on(\textit{container}, \textit{surface}). We denote the transition after replacing object names with object types as:
\begin{equation}
    \hat T(\hat a) = ( \hat G_0, \hat G_1, \mathrm{\hat{eff}^+},\mathrm{\hat{eff}}^-)
\end{equation}

After replacing object names with their corresponding object types, we transform the natural-language action description $a$ into an abstract action $\hat{a}$, represented as $\texttt{action\_name}(\mathrm{param})$, where $\mathrm{param}$ denotes the list of object types involved in the action. We then group the transitions according to the abstract action $\hat{a}$. We denote the shared abstract action as an action pattern $\hat{a}_p$ and the group $\Gamma_{\hat{a}_p}$ for this action pattern $\hat{a}_p$ can be formulated as:
\begin{equation}
    \Gamma_{\hat{a}_p}=\{\hat{T}_i(\hat a)|\hat{a}=\hat{a}_p\}
\end{equation}
Each transition $\hat{T}_i$ consists of the initial symbolic state
$G_{0,i}=(O_{0,i},E_{0,i},A_{0,i})$ and the corresponding add and delete effects,
$\hat{\mathrm{eff}}^+_{i}$ and $\hat{\mathrm{eff}}^-_{i}$. The operator preconditions are induced by identifying predicates that are consistently present in the initial states of all transitions within the same action pattern:
\begin{equation}
\mathrm{pre}
=
\bigcap_{i=1}^{|\Gamma_{\hat a_p}|}
(\hat E_{0,i}\cup\hat A_{0,i}),
\end{equation}
Similarly, we can induce the effects as:
\begin{equation}
\mathrm{eff}^+
=
\bigcap_{i=1}^{|\Gamma_{\hat a_p}|}
\hat{\mathrm{eff}}^+_{i},\ 
\mathrm{eff}^-
=
\bigcap_{i=1}^{|\Gamma_{\hat a_p}|}
\hat{\mathrm{eff}}^-_{i},
\end{equation}
In practice, the set intersection is approximated by setting a threshold on predicate occurrence frequency. With the preconditions and effects, we can format them in the PDDL grammar and output the domain file for PDDL planning. In this domain file, symbolic world rules are encoded that can be used for unseen new tasks.

\subsection{Online Task Planning}\label{OTP Paragraph}
During deployment, symbolic planning requires two inputs: (1) a PDDL domain, which specifies reusable action operators, and (2) a PDDL problem, which defines the initial state and the desired goal. While the proposed framework induces the domain from demonstrations as in Section \ref{SPI Paragraph}, the PDDL problem must be constructed online from the current observation and the user instruction.

To construct the initial state, we reuse the proposed scene graph generation pipeline (Section \ref{SGG Paragraph}) as a symbolic grounding module. Given an RGB image captured by the robot, the pipeline generates a planning-ready symbolic scene graph, which is subsequently converted into PDDL.

To specify the task goal, we prompt the VLM to translate a natural-language instruction into its symbolic representation using the induced planning knowledge. The prompt is shown in Fig. \ref{fig:prompt}(B). The resulting symbolic goal and initial state together define the PDDL problem. Finally, the induced PDDL domain and the generated PDDL problem are passed to the PyperPlan planner in Unified-Planning \cite{micheli2025unified} to generate an executable action plan.

\section{Experiments}
Our experiments aim to answer three research questions: (Q1) Can the proposed symbolic boundary detection method extract accurate symbolic-consistent segments? (Q2) Can the proposed scene graph generation framework generate accurate symbolic scene graphs? (Q3) Is the extracted scene graph representation planning-ready, and what planning knowledge can be induced from it?

\begin{table}[!t]
\centering
\vspace{6pt}
\caption{Overview of the Evaluation Tasks from RoboCOIN Dataset}
\label{tab:tasks}
\begin{tabular}{c l l c}
\toprule
\textbf{No.} & \textbf{Task Name} & \textbf{Actions} & \textbf{\# Objects} \\
\midrule

\multicolumn{4}{l}{\textbf{Robot: }AgileX Cobot Magic} \\
\midrule
1 & Pour Water Pink Cup & grasp, pour, place & 2 \\
2 & Storage Fruit Basket & grasp, place & 6 \\
3 & Storage Fruit Bowl & grasp, place & 6 \\
4 & Wipe the Table & stand, wipe & 2 \\
5 & Make Fruit Salad & grasp, place & 6 \\

\midrule
\multicolumn{4}{l}{\textbf{Robot: }Galaxea R1 Lite} \\
\midrule
6 & Pour Liquid & grasp, pour, place & 3 \\
7 & Pour Solid & grasp, pour, place & 3 \\
8 & Toggle Drawer Red & open, close & 1--5 \\
9 & Toggle Drawer Yellow & open, close & 1--7 \\
\midrule
\multicolumn{4}{l}{\textbf{Robot: }Realman RMC AIDA L} \\
\midrule
10 & Pass Bowl & grasp, pass, place & 1 \\
11 & Basket Storage Banana & grasp, place & 2 \\
12 & Fruit Storage & grasp, place & 2--3 \\

\bottomrule
\end{tabular}
\end{table}

\subsection{Data, Tasks and Evaluation Metrics}
We select 12 tasks from the bimanual manipulation dataset RoboCOIN \cite{wu2025robocoin}, with different embodiments and diverse task and action categories. Details can be found in Table \ref{tab:tasks}. We randomly sample five demonstrations from each task. We annotate the dataset using a scene graph annotator tool developed based on ATLAS \cite{stanovcic2026atlas}, where both symbolic-consistent segments and scene graphs are annotated. These data and tasks are used to evaluate symbolic boundary detection, scene graph generation, and inducing operators for task planning. To answer (Q1), symbolic boundary selection is evaluated using Detection Rate (F1 under a $\pm1$s tolerance), Number Error, and Mean Absolute Error (MAE). For (Q2), scene graph generation is evaluated on relations (Rel.), attributes (Attr.), and the complete graph (Both) using VLM Calls/Key Frame (Calls/KF), Precision, Recall, F1, and Exact Match (EM) metrics.

\begin{figure*}[!t]
    \centering
    \vspace{6pt}
    \includegraphics[width=0.9\linewidth]{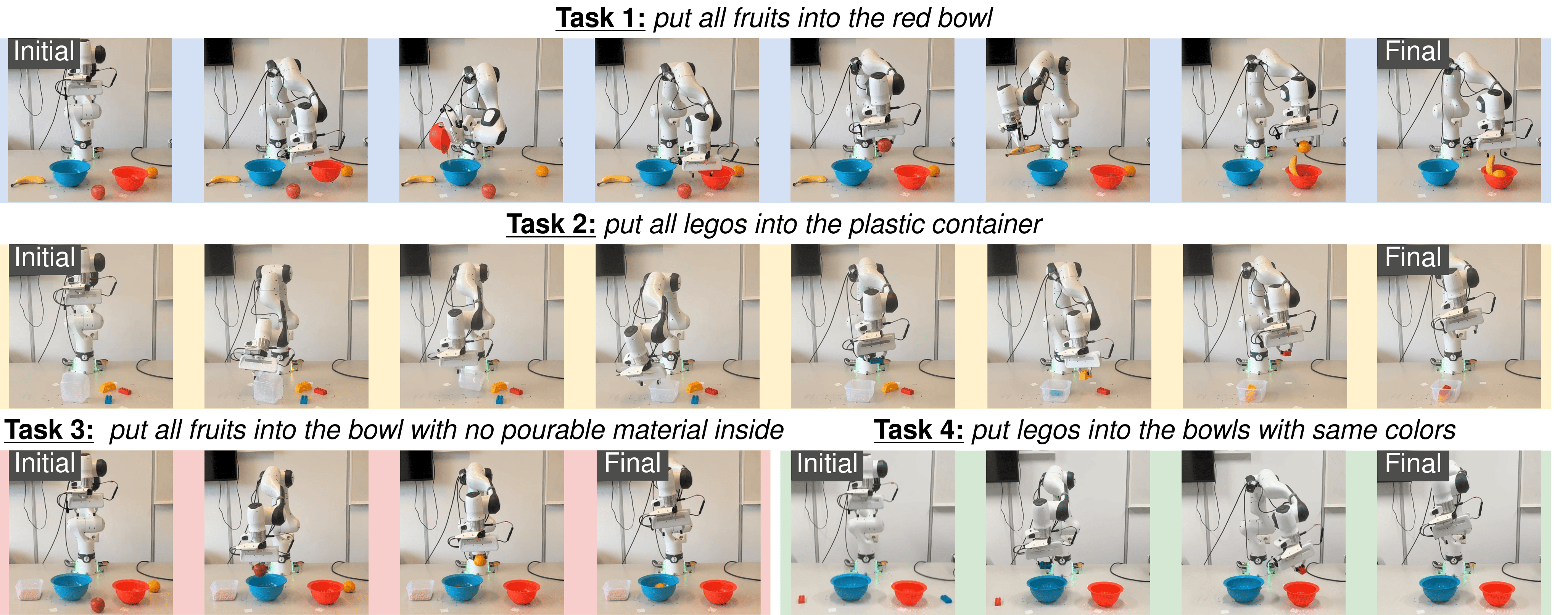}
    \caption{Representative execution snapshots of four previously unseen real-world manipulation tasks. Images are arranged chronologically from left to right. In Task 1, the red bowl initially contains beans, requiring the robot to pour them out before transferring the fruits. In Task 2, the plastic container is initially tilted, requiring the robot to place it upright before collecting the Lego blocks. In Task 3, only the blue bowl is initially empty, so the robot selects it as the target container for the fruits. In Task 4, the robot sorts the Lego blocks according to their colors.}
    \label{fig:experiment}
\end{figure*}

For task planning evaluation, we demonstrate four real-world manipulation tasks using a Franka Emika FR3 robot with an Intel RealSense D435i hand-eye RGB camera. These tasks involve unseen objects and scene configurations that are not included in the RoboCOIN demonstrations used for operator induction. Task details and representative executions are shown in Fig.~\ref{fig:experiment}. 

\begin{figure}[!t]
    \centering
    \includegraphics[width=0.8\linewidth]{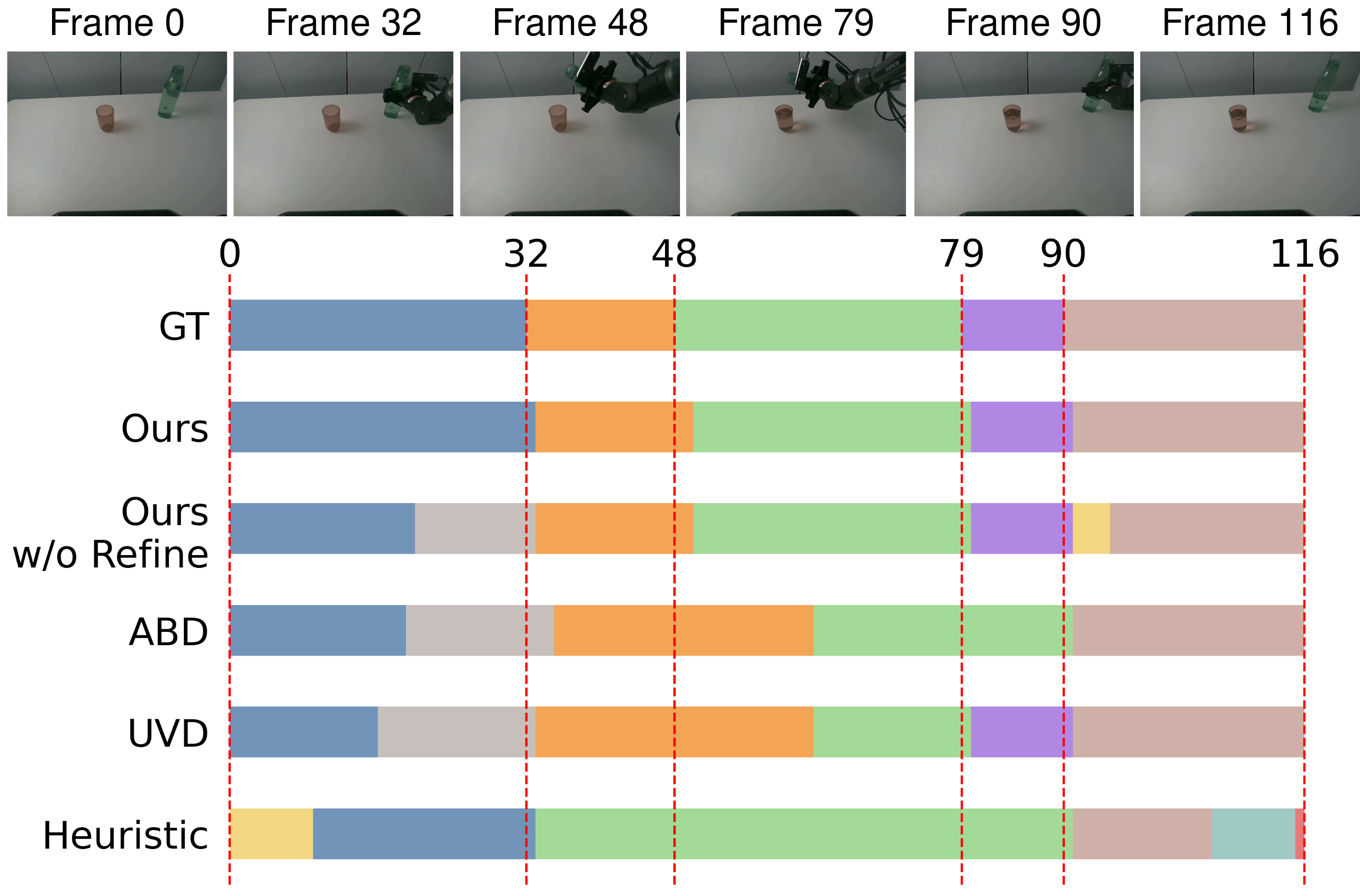}
    \caption{Example symbolic boundary detection on a pouring task. The colored bars visualize the segments between the boundaries, and the red dotted lines visualize the ground truth boundary frames. The ground truth boundaries' corresponding frames are shown at the top of the figure.}
    \label{fig:qualitative_seg}
\end{figure}

\subsection{Baselines}
For evaluation of symbolic boundary detection (Q1), we compare our proposed method against the following baselines and ablated versions of our proposed method:
\begin{itemize}
    \item \textcolor{blue}{\textbf{Action Boundary Detection (ABD):} ABD detects action boundaries based on changes in cosine similarity between visual features \cite{du2022fast}. We use the object-centric feature variant introduced in \cite{yang2025extracting}.}
    \item \textcolor{blue}{\textbf{Universal Visual Decomposer (UVD):} UVD segments long-horizon demonstrations into subtasks \cite{zhang2024universal}, based on the assumption that visual embedding distances increase monotonically within each segment.}
    \item \textcolor{blue}{\textbf{Heuristics:} Following \cite{chen2025towards}, we use a proprioception-based heuristic to identify boundaries based on changes in gripper state or near-zero end-effector velocity.}
    \item \textcolor{blue}{\textbf{Ours without Refinement:} An ablated variant of our method that combines proximity- and gripper-based segments without further refinement.}
\end{itemize}

For scene graph generation evaluation (Q2), we used midframes extracted from our symbolic-consistent segments and compared our method with two single-frame scene graph generation baselines:
\begin{table}[!t]
\centering
\caption{Boundary Detection Comparison}
\label{tab:boundary_detection}
\begin{tabularx}{\linewidth}{p{2cm} c c c}
\toprule
\textbf{Method} & \textbf{Detection Rate$\uparrow$} & \textbf{Number Error$\downarrow$} & \textbf{MAE$\downarrow$} \\
\midrule
ABD             & 0.560& 1.150& 2.556\\
UVD             & 0.751& 0.867& 2.466\\
Heuristics      & 0.495& 3.550& \textbf{1.418}\\
Ours w/o Refine & 0.630& 3.467& 1.497\\
Ours            & \textbf{0.889}& \textbf{0.367}& 1.521\\
\bottomrule
\end{tabularx}
\end{table}

\begin{table}[!t]
\centering
\caption{Scene Graph Generation Comparison}
\label{tab:sgg_comparison}
\begin{tabularx}{\linewidth}{l X r c c c c}
\toprule
\makecell{\textbf{Method}\\}
&
\makecell{\textbf{Calls}\\\textbf{/KF$\downarrow$}}
&
\makecell{\textbf{Type}\\}
&
\makecell{\textbf{Precision}\\$\uparrow$}
&
\makecell{\textbf{Recall}\\$\uparrow$}
&
\makecell{\textbf{F1}\\$\uparrow$}
&
\makecell{\textbf{EM}\\$\uparrow$}\\\midrule

\multirow{3}{*}{PRISM-0}
& \multirow{3}{*}{6.697}
& Rel.  &  0.736    &   0.685   &  0.710    &   0.199   \\
& & Attr. & N/A & N/A & N/A & N/A \\
& & Both & N/A & N/A & N/A & N/A \\
\midrule

\multirow{3}{*}{\shortstack[l]{VeriGraph\\SGG}}
& \multirow{3}{*}{1.000}
& Rel.  &     0.824 & 0.832  & 0.828  & 0.431 \\
& & Attr. &    0.505  &  0.491  &0.498  & 0.028 \\
& & Both &   0.657  &  0.650  & 0.653  & 0.009 \\
\midrule

\multirow{3}{*}{Ours}
& \multirow{3}{*}{1.986}
& Rel.  & \textbf{0.930} & \textbf{0.939} & \textbf{0.935} & \textbf{0.778} \\
& & Attr. & \textbf{0.896} & \textbf{0.905} & \textbf{0.901} & \textbf{0.678} \\
& & Both & \textbf{0.912} & \textbf{0.921} & \textbf{0.916} & \textbf{0.563} \\
\bottomrule
\end{tabularx}
\end{table}

\begin{itemize}
    \item \textbf{PRISM-0:} PRISM-0 is a zero-shot scene graph generation pipeline that performs pairwise relation inference of object-object relations with a geometry filter \cite{elskhawy2025prism}. Since we use more advanced models, we adapt this pipeline with chain-of-thought prompting.
    \item  \textbf{VeriGraph SGG:} VeriGraph enables downstream VLM reasoning of robotic tasks with scene graphs \cite{ekpo2026verigraph}. It extracts scene graphs with chain-of-thought, simple one-stage prompting. Only the scene graph generator (SGG) is used for the baseline.
\end{itemize}

For fairness in comparison, we use the GPT-5 model for all scene graph generation experiments with the same predicate vocabulary. Originally, for both baselines, attributes are not included. Due to its pairwise reasoning structure, we have not included attribute inference in PRISM-0, but we add this feature to VeriGraph by slightly modifying its prompt.

\begin{table}[!t]
\centering
\vspace{6pt}
\caption{Planning Performances of Different Tasks}
\label{tab:planning}
\begin{tabular}{lcccc}
\toprule
 & \textbf{Task 1} & \textbf{Task 2} & \textbf{Task 3} & \textbf{Task 4} \\
\midrule
Planning Success Rate & 5/5 & 3/5 & 4/5 & 5/5 \\
\bottomrule
\end{tabular}
\end{table}

\begin{table*}[!b]
\centering
\caption{Examples of Automatically Induced Symbolic Operators from Demonstrations}
\label{tab:operators}
\scriptsize
\setlength{\tabcolsep}{3pt}
\renewcommand{\arraystretch}{0.9}
\begin{tabularx}{\textwidth}{l c X X}
\toprule
\textbf{Operator} &
\textbf{Parameters} &
\textbf{Preconditions} &
\textbf{Effects} \\
\midrule

\texttt{grasp\_obj}
&
(\textit{gripper}, \textit{object})
&
\makecell[l]{
gripper\_empty(\textit{gripper}),
on(\textit{object}, \textit{surface})
}
&
\makecell[l]{
holding(\textit{gripper}, \textit{object}),
$\neg$ on(\textit{object}, \textit{surface}),\\
$\neg$ gripper\_empty(\textit{gripper})
}
\\

\midrule

\texttt{place\_obj}
&
(\textit{gripper}, \textit{object}, \textit{container})
&
\makecell[l]{
holding(\textit{gripper}, \textit{object}),
on(\textit{container}, \textit{table}),\\
upright(\textit{container}),
no\_pourable(\textit{container})
}
&
\makecell[l]{
inside(\textit{object}, \textit{container}),
gripper\_empty(\textit{gripper}),\\
$\neg$ holding(\textit{gripper}, \textit{object})
}
\\

\midrule

\texttt{pass}
&
(\textit{container}, \textit{gripper1}, \textit{gripper2})
&
\makecell[l]{
holding(\textit{gripper1}, \textit{container}),
gripper\_empty(\textit{gripper2}),\\
upright(\textit{container}),
no\_pourable(\textit{container})}
&
\makecell[l]{
holding(\textit{gripper2}, \textit{container}),
gripper\_empty(\textit{gripper1}),\\
$\neg$ holding(\textit{gripper1}, \textit{container}),
$\neg$ gripper\_empty(\textit{gripper2})}
\\

\midrule

\texttt{pour}
&
(\textit{gripper}, \textit{container1}, \textit{container2})
&
\makecell[l]{
holding(\textit{gripper}, \textit{container1}),
upright(\textit{container2}),\\
on(\textit{container2}, \textit{table}),
contain\_pourable(\textit{container1}),\\
no\_pourable(\textit{container2})
}
&
\makecell[l]{
contain\_pourable(\textit{container2}),
no\_pourable(\textit{container1}),\\
$\neg$ contain\_pourable(\textit{container1}),
$\neg$ no\_pourable(\textit{container2})
}
\\



\bottomrule

\end{tabularx}
\end{table*}

\begin{figure}
    \centering
    \includegraphics[width=0.95\linewidth]{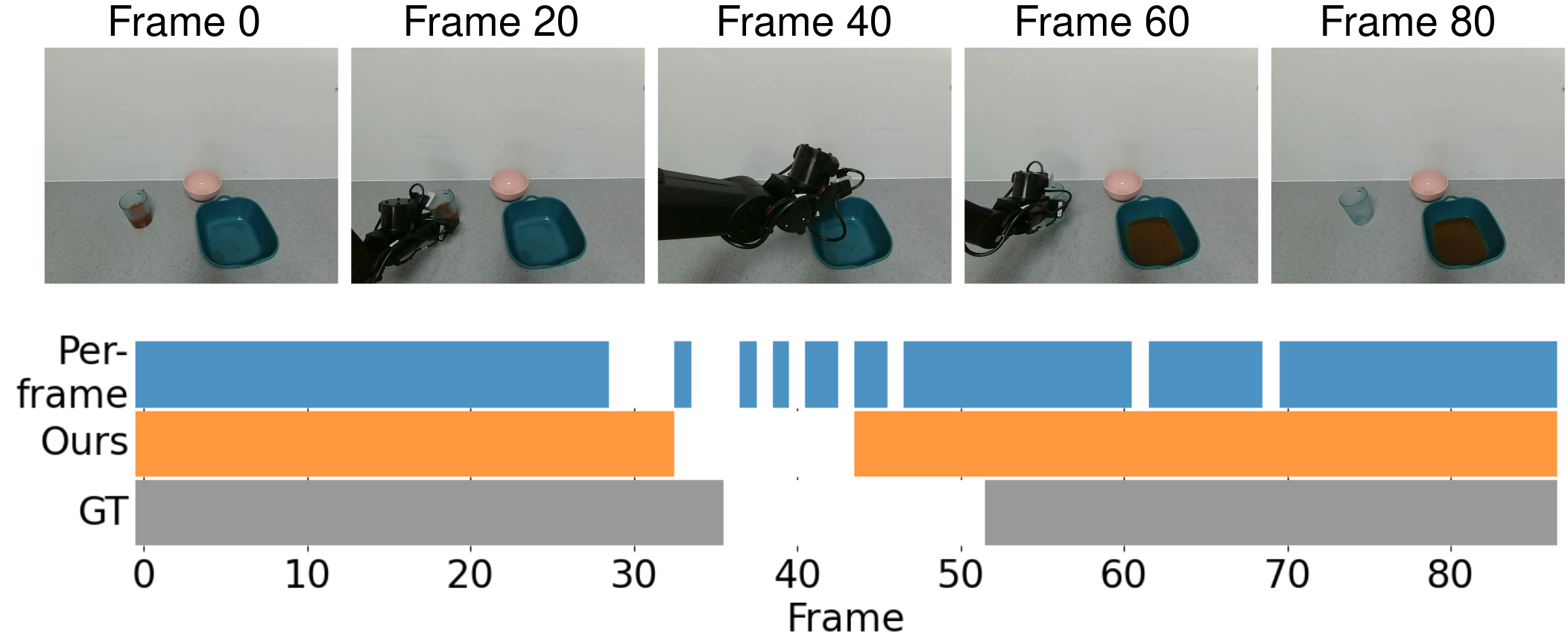}
    \caption{Comparison of per-frame and symbolic-consistent segment-level scene graph generation. Colored intervals indicate when the attribute \textit{upright(glass cup)} is predicted to hold. Per-frame inference suffers from transient prediction errors, whereas symbolic-consistent segmentation yields temporally consistent symbolic states.}
    \label{fig:qualitative}
\end{figure}

\section{Results}
\subsection{Symbolic Boundary Detection Results}

To answer (Q1), we first evaluate whether the proposed symbolic boundary detection method can accurately identify symbolic-consistent segments. The results of symbolic boundary detection are shown in Table \ref{tab:boundary_detection}. Our method achieves the highest Detection Rate (0.889), outperforming the strongest baseline (UVD) by 13.8 percentage points. It also yields the smallest Number Error (0.367), indicating that the refinement effectively suppresses over- and under-segmentation. Although the heuristic baseline achieves the lowest MAE, its substantially lower Detection Rate and highest number error suggest that it is prone to over-segmentation.

Qualitatively, as shown in Fig. \ref{fig:qualitative_seg}, \textcolor{blue}{vision-based methods may detect visual changes that do not correspond to actual symbolic state changes, as illustrated by the false positive boundary between true positive boundary frames 0–32. In contrast, the heuristic baseline over-segments due to inconsistent motion-velocity patterns and misses semantic events such as pouring that occur without gripper events. By combining visual object proximity with robot proprioception, our method produces more reliable symbolic boundaries.} 

\subsection{Scene Graph Generation Results}
To answer (Q2), we evaluate the quality of the generated scene graphs. The results are summarized in Table~\ref{tab:sgg_comparison}. Prompting in the VeriGraph \cite{ekpo2026verigraph} manner requires only one VLM call per key frame but often produces incomplete or hallucinated scene graphs, resulting in relatively low precision, recall, F1, and exact match (EM), especially for attribute prediction. PRISM-0 \cite{elskhawy2025prism} adopts pairwise prompting, which is effective for relation prediction but does not naturally support object attribute prediction. In addition, processing each object pair independently limits global scene reasoning and may lead to inconsistent relation predictions.

Overall, our method achieves the best performance across all evaluated metrics. Compared with VeriGraph-style prompting, our method requires a moderate increase in VLM calls (1.986 vs.~1.000 Calls/KF) while substantially improving relation and attribute prediction. Compared with PRISM-0, our method provides unified relation and attribute prediction with higher relation accuracy while requiring fewer than two VLM calls per key frame. Figure~\ref{fig:qualitative} further demonstrates the importance of symbolic boundary detection before scene graph generation. Compared with an ablated per-frame inference variant, generating one scene graph for each symbolic-consistent segment enhances temporal consistency of symbolic representations while avoiding excessive VLM calls.


\subsection{PDDL Induction Results}

To answer (Q3), we evaluate whether the PDDL operators induced from 12 RoboCOIN tasks could generalize to output feasible plans in unseen long-horizon manipulation tasks. As shown in Fig.~\ref{fig:experiment}, the induced domain is reused without modification to plan four real-world tasks involving novel objects and scene configurations. Using the generated scene graphs as symbolic initial states, the planner successfully produces feasible plans, achieving the success rates reported in Table~\ref{tab:planning}.

Representative induced operators are shown in Table~\ref{tab:operators}. \textcolor{blue}{Without manually programming or modifying PDDL operators}, the induced operators exhibit interpretable symbolic structures and can be directly reused for planning in previously unseen tasks. \textcolor{blue}{Regarding the failure cases, in Task 2, the VLM incorrectly labels the tilted transparent plastic container as \texttt{upright}, whereas in Task 3, it incorrectly predicts whether the container contains pourable contents. These cases illustrate how errors in VLM-based scene graph grounding can propagate to downstream planning.}

\section{Conclusion \textcolor{blue}{and Discussion}}
This paper presents a framework for converting robotic demonstrations into planning-ready symbolic representations. We introduce a framework that first segments demonstrations into symbolic-consistent segments, enabling efficient scene graph generation and enhancing temporal consistency. \textcolor{blue}{With a three-stage scene graph generation procedure comprising symbolic query generation, scene graph completion, and support relation completion}, the proposed framework generates symbolic scene graphs accurately and efficiently. Furthermore, we demonstrate that the generated scene graphs can be automatically lifted into reusable PDDL operators, establishing an automated pipeline from robotic demonstrations to symbolic task planning. \textcolor{blue}{However, our evaluation is limited to 60 demonstration episodes across 12 tasks, and broader evaluation is needed to assess generalization across more diverse tasks and environments. The current method also relies on predefined object and predicate vocabularies, manually selected thresholds, and handcrafted heuristics, which may limit its scalability. Future work will explore larger and more diverse datasets while relaxing these assumptions.}






\bibliographystyle{IEEEtran}
\bibliography{Reference_short}

@article{wu2025robocoin,
  title={Robocoin: An open-sourced bimanual robotic data collection for integrated manipulation},
  author={Wu, Shihan and Liu, Xuecheng and Xie, Shaoxuan and Wang, Pengwei and Li, Xinghang and Yang, Bowen and Li, Zhe and Zhu, Kai and Wu, Hongyu and Liu, Yiheng and others},
  journal={arXiv preprint arXiv:2511.17441},
  year={2025}
}

@inproceedings{lu2025koi,
  title={KOI: Accelerating Online Imitation Learning via Hybrid Key-state Guidance},
  author={Lu, Jingxian and Xia, Wenke and Wang, Dong and Wang, Zhigang and Zhao, Bin and Hu, Di and Li, Xuelong},
  booktitle={Proc. Conf. Robot Learn.},
  year={2025},
  organization={PMLR}
}

@inproceedings{
ye2026unidomain,
title={UniDomain: Pretraining a Unified {PDDL} Domain from Real-World Demonstrations for Generalizable Robot Task Planning},
author={Haoming Ye and Yunxiao Xiao and Cewu Lu and Panpan Cai},
booktitle={Adv. Neural Inf. Process. Syst.},
year={2026}
}

@inproceedings{yang2025extracting,
  title={Extracting Visual Plans from Unlabeled Videos via Symbolic Guidance},
  author={Yang, Wenyan and Tikna, Ahmet and Zhao, Yi and Zhang, Yuying and Palopoli, Luigi and Roveri, Marco and Pajarinen, Joni},
  booktitle={Proc. Conf. Robot Learn.},
  year={2025},
  organization={PMLR}
}

@inproceedings{zhang2024universal,
  title={Universal visual decomposer: Long-horizon manipulation made easy},
  author={Zhang, Zichen and Li, Yunshuang and Bastani, Osbert and Gupta, Abhishek and Jayaraman, Dinesh and Ma, Yecheng Jason and Weihs, Luca},
  booktitle={Proc. IEEE Int. Conf. Robot. Autom.},
  year={2024},
  organization={IEEE}
}

@inproceedings{du2022fast,
  title={Fast and unsupervised action boundary detection for action segmentation},
  author={Du, Zexing and Wang, Xue and Zhou, Guoqing and Wang, Qing},
  booktitle={Proc. IEEE/CVF Conf. Comput. Vis. Pattern Recognit.},
  year={2022}
}

@inproceedings{li2025okami,
  title={OKAMI: Teaching Humanoid Robots Manipulation Skills through Single Video Imitation},
  author={Li, Jinhan and Zhu, Yifeng and Xie, Yuqi and Jiang, Zhenyu and Seo, Mingyo and Pavlakos, Georgios and Zhu, Yuke},
  booktitle={Proc. Conf. Robot Learn.},
  year={2025},
  organization={PMLR}
}

@inproceedings{wang2025vlm,
  title={Vlm see, robot do: Human demo video to robot action plan via vision language model},
  author={Wang, Beichen and Zhang, Juexiao and Dong, Shuwen and Fang, Irving and Feng, Chen},
  booktitle={Proc. IEEE/RSJ Int. Conf. Intell. Robots Syst.},
  year={2025},
  organization={IEEE}
}

@inproceedings{chen2025towards,
  title={Towards Effective Utilization of Mixed-Quality Demonstrations in Robotic Manipulation via Segment-Level Selection and Optimization},
  author={Chen, Jingjing and Fang, Hongjie and Fang, Hao-Shu and Lu, Cewu},
  booktitle={Proc. IEEE Int. Conf. Robot. Autom.},
  year={2025},
  organization={IEEE}
}

@article{caccavale2019kinesthetic,
  title={Kinesthetic teaching and attentional supervision of structured tasks in human--robot interaction},
  author={Caccavale, Riccardo and Saveriano, Matteo and Finzi, Alberto and Lee, Dongheui},
  journal={Auton. Robots},
  volume={43},
  number={6},
  year={2019},
  publisher={Springer}
}

@article{eiband2023online,
  title={Online task segmentation by merging symbolic and data-driven skill recognition during kinesthetic teaching},
  author={Eiband, Thomas and Liebl, Johanna and Willibald, Christoph and Lee, Dongheui},
  journal={Robot. Auton. Syst.},
  year={2023},
  publisher={Elsevier}
}

@inproceedings{liu2024grounding,
  title={Grounding dino: Marrying dino with grounded pre-training for open-set object detection},
  author={Liu, Shilong and Zeng, Zhaoyang and Ren, Tianhe and Li, Feng and Zhang, Hao and Yang, Jie and Jiang, Qing and Li, Chunyuan and Yang, Jianwei and Su, Hang and others},
  booktitle={Proc. Eur. Conf. Comput. Vis.},
  year={2024},
  organization={Springer}
}

@article{carion2025sam,
  title={Sam 3: Segment anything with concepts},
  author={Carion, Nicolas and Gustafson, Laura and Hu, Yuan-Ting and Debnath, Shoubhik and Hu, Ronghang and Suris, Didac and Ryali, Chaitanya and Alwala, Kalyan Vasudev and Khedr, Haitham and Huang, Andrew and others},
  journal={arXiv preprint arXiv:2511.16719},
  year={2025}
}

@inproceedings{chen2025video,
  title={Video Depth Anything: Consistent Depth Estimation for Super-Long Videos},
  author={Chen, Sili and Guo, Hengkai and Zhu, Shengnan and Zhang, Feihu and Huang, Zilong and Feng, Jiashi and Kang, Bingyi},
  booktitle={Proc. IEEE/CVF Conf. Comput. Vis. Pattern Recognit.},
  year={2025},
  organization={IEEE}
}

@inproceedings{reimers2019sentence,
  title={Sentence-bert: Sentence embeddings using siamese bert-networks},
  author={Reimers, Nils and Gurevych, Iryna},
  booktitle={Proc. Conf. Empir. Methods Nat. Lang. Process. (EMNLP-IJCNLP)},
  year={2019}
}

@article{elskhawy2025prism,
  title={Prism-0: A predicate-rich scene graph generation framework for zero-shot open-vocabulary tasks},
  author={Elskhawy, Abdelrahman and Li, Mengze and Navab, Nassir and Busam, Benjamin},
  journal={arXiv preprint arXiv:2504.00844},
  year={2025}
}

@article{dutta2025open,
  title={Open world scene graph generation using vision language models},
  author={Dutta, Amartya and Mehrab, Kazi Sajeed and Sawhney, Medha and Neog, Abhilash and Khurana, Mridul and Fatemi, Sepideh and Pradhan, Aanish and Maruf, M and Lourentzou, Ismini and Daw, Arka and others},
  journal={arXiv preprint arXiv:2506.08189},
  year={2025}
}

@inproceedings{li2024pixels,
  title={From pixels to graphs: Open-vocabulary scene graph generation with vision-language models},
  author={Li, Rongjie and Zhang, Songyang and Lin, Dahua and Chen, Kai and He, Xuming},
  booktitle={Proc. IEEE/CVF Conf. Comput. Vis. Pattern Recognit.},
  year={2024}
}

@inproceedings{mitra2024compositional,
  title={Compositional chain-of-thought prompting for large multimodal models},
  author={Mitra, Chancharik and Huang, Brandon and Darrell, Trevor and Herzig, Roei},
  booktitle={Proc. IEEE/CVF Conf. Comput. Vis. Pattern Recognit.},
  year={2024}
}

@inproceedings{gu2024conceptgraphs,
  title={Conceptgraphs: Open-vocabulary 3d scene graphs for perception and planning},
  author={Gu, Qiao and Kuwajerwala, Ali and Morin, Sacha and Jatavallabhula, Krishna Murthy and Sen, Bipasha and Agarwal, Aditya and Rivera, Corban and Paul, William and Ellis, Kirsty and Chellappa, Rama and others},
  booktitle={Proc. IEEE Int. Conf. Robot. Autom.},
  year={2024},
  organization={IEEE}
}

@inproceedings{aregbede2025here,
  title={Here's your PDDL Problem File! On Using VLMs for Generating Symbolic PDDL Problem Files},
  author={Aregbede, Victor and Forte, Paolo and Gupta, Himanshu and Andreasson, Henrik and K{\"o}ckemann, Uwe and Lilienthal, Achim J},
  booktitle={Proc. IEEE Int. Conf. Robot. Autom.},
  year={2025},
  organization={IEEE}
}

@inproceedings{shirai2024vision,
  title={Vision-language interpreter for robot task planning},
  author={Shirai, Keisuke and Beltran-Hernandez, Cristian C and Hamaya, Masashi and Hashimoto, Atsushi and Tanaka, Shohei and Kawaharazuka, Kento and Tanaka, Kazutoshi and Ushiku, Yoshitaka and Mori, Shinsuke},
  booktitle={Proc. IEEE Int. Conf. Robot. Autom.},
  year={2024},
  organization={IEEE}
}

@inproceedings{ao2025llm,
  title={LLM-as-BT-Planner: Leveraging LLMs for behavior tree generation in robot task planning},
  author={Ao, Jicong and Wu, Fan and Wu, Yansong and Swiki, Abdalla and Haddadin, Sami},
  booktitle={Proc. IEEE Int. Conf. Robot. Autom.},
  year={2025},
  organization={IEEE}
}

@inproceedings{zhao2026video,
  title={Video-to-bt: Generating reactive behavior trees from human demonstration videos for robotic assembly},
  author={Zhao, Xiwei and Wang, Yiwei and Wu, Yansong and Wu, Fan and Sun, Teng and Miao, Zhonghua and Haddadin, Sami and Knoll, Alois},
  booktitle={Proc. IEEE Int. Conf. Robot. Autom.},
  year={2026},
  organization={IEEE}
}

@inproceedings{ekpo2026verigraph,
  title={Verigraph: Scene graphs for execution verifiable robot planning},
  author={Ekpo, Daniel and Levy, Mara and Suri, Saksham and Huynh, Chuong and Swaminathan, Archana and Shrivastava, Abhinav},
  booktitle={Proc. IEEE Int. Conf. Robot. Autom.},
  year={2026},
  organization={IEEE}
}

@inproceedings{stanovcic2026atlas,
  title={ATLAS: An Annotation Tool for Long-horizon Robotic Action Segmentation},
  author={Stanovcic, Sergej and Sliwowski, Daniel and Lee, Dongheui},
  booktitle={Proc. IEEE Int. Conf. Adv. Robot. Social Impacts (ARSO)},
  year={2026},
  organization={IEEE}
}

@article{li2024scene,
  title={Scene graph generation: A comprehensive survey},
  author={Li, Hongsheng and Zhu, Guangming and Zhang, Liang and Jiang, Youliang and Dang, Yixuan and Hou, Haoran and Shen, Peiyi and Zhao, Xia and Shah, Syed Afaq Ali and Bennamoun, Mohammed},
  journal={Neurocomputing},
  year={2024},
  publisher={Elsevier}
}

@article{micheli2025unified,
  title={Unified Planning: Modeling, manipulating and solving AI planning problems in Python},
  author={Micheli, Andrea and Bit-Monnot, Arthur and R{\"o}ger, Gabriele and Scala, Enrico and Valentini, Alessandro and Framba, Luca and Rovetta, Alberto and Trapasso, Alessandro and Bonassi, Luigi and Gerevini, Alfonso Emilio and others},
  journal={SoftwareX},
  year={2025},
  publisher={Elsevier}
}
\end{document}